\documentclass[letterpaper]{article} 
\usepackage[preprint]{aaai2027} 
\usepackage[hyphens]{url}  
\usepackage{graphicx} 
\usepackage{natbib}  
\usepackage{caption} 
\usepackage{booktabs}
\usepackage{amsmath}
\usepackage{amssymb}
\usepackage{tikz}
\usetikzlibrary{arrows.meta,positioning}
\newcommand{\biasOSTenLLMrecal}{.140}

\newcommand{\biasOSThirtyLLMrecal}{.080}

\newcommand{\biasOSTwentyLLMrecal}{.098}

\newcommand{\biasPFSTenWM}{.081}

\newcommand{\biasPFSTwentyKept}{.101}

\newcommand{\cEfourOSBonLLM}{.634}
\newcommand{\cEfourOSEonLLM}{.643}
\newcommand{\cEfourOSLLM}{.640}
\newcommand{\cEfourOSWMonLLM}{.641}

\newcommand{\closerEtwoPFSvsE}{100}

\newcommand{\corrOSLLMWM}{0.28}
\newcommand{\corrOSWMA}{0.91}
\newcommand{\corrOSWME}{0.90}
\newcommand{\corrPFSWMA}{0.97}
\newcommand{\corrPFSWME}{0.92}

\newcommand{\covOSTenLLMrecal}{96}
\newcommand{\covOSTenWM}{93}

\newcommand{\covOSTenWMrmap}{99}

\newcommand{\covOSThirtyLLM}{94}

\newcommand{\covOSTwentyLLM}{92}
\newcommand{\covOSTwentyLLMrecal}{95}

\newcommand{\covPFSTenWM}{100}

\newcommand{\errCenteredLLM}{0.328}

\newcommand{\errEoneOSLLM}{0.503}
\newcommand{\errEoneOSTX}{0.256}
\newcommand{\errEoneOSWM}{0.223}
\newcommand{\errEoneOSWMonA}{0.222}
\newcommand{\errEonePFSE}{0.173}
\newcommand{\errEonePFSTX}{0.173}
\newcommand{\errEonePFSWM}{0.134}
\newcommand{\errEonePFSWMonA}{0.138}

\newcommand{\errEtwoOSLLM}{0.605}
\newcommand{\errEtwoOSTX}{0.150}
\newcommand{\errEtwoOSWM}{0.176}
\newcommand{\errEtwoOSWMonA}{0.182}
\newcommand{\errEtwoPFSE}{0.327}
\newcommand{\errEtwoPFSTX}{0.135}
\newcommand{\errEtwoPFSWM}{0.098}
\newcommand{\errEtwoPFSWMonA}{0.100}
\newcommand{\faEtwoOSE}{63}
\newcommand{\faEtwoOSLLMcal}{11}
\newcommand{\faEtwoOSWM}{32}
\newcommand{\faEtwoOSWMcal}{5}
\newcommand{\faEtwoPFSE}{67}
\newcommand{\faEtwoPFSWM}{33}
\newcommand{\faEtwoPFSWMcal}{0}

\newcommand{\faclearPFSMax}{4}

\newcommand{\factorLLM}{1.5}

\newcommand{\faonAOSThirtyA}{20}
\newcommand{\faonAOSThirtyWM}{1}
\newcommand{\faonAOSTwentyA}{15}
\newcommand{\faonAOSTwentyWM}{1}

\newcommand{\foundPFSTwentyE}{45}

\newcommand{\foundPFSTwentyWM}{30}

\newcommand{\foundonAPFSTwentyA}{47}
\newcommand{\foundonAPFSTwentyWM}{30}
\newcommand{\gainWidthOSTenLLMrecal}{11}
\newcommand{\gainWidthPFSTenWM}{26}

\newcommand{\medLogOELLM}{$-$0.43}

\newcommand{\nEfourOS}{30}
\newcommand{\nEfourPFS}{24}
\newcommand{\nEoneOS}{44}
\newcommand{\nEoneOSA}{25}

\newcommand{\nEonePFS}{43}
\newcommand{\nEonePFSA}{31}
\newcommand{\nEtwoOS}{20}
\newcommand{\nEtwoOSA}{14}

\newcommand{\nEtwoPFS}{15}
\newcommand{\nEtwoPFSA}{14}
\newcommand{\nTrialsAOS}{6}
\newcommand{\nTrialsAPFS}{6}
\newcommand{\nTrialsOS}{10}
\newcommand{\nTrialsPFS}{7}
\newcommand{\narrowerLLMrecal}{100}
\newcommand{\narrowerPFSvsE}{100}
\newcommand{\ncEfourOSLLM}{20}
\newcommand{\nzEfourOSLLM}{19}

\newcommand{\pEfivePFSSix}{0.33}
\newcommand{\pEfivePFSThree}{0.11}

\newcommand{\pEfourOSvsE}{0.088}
\newcommand{\pEfourPFSvsB}{0.0022}
\newcommand{\pEfourPFSvsE}{0.11}
\newcommand{\pEoneOSvsE}{0.97}
\newcommand{\pEonePFSvsE}{0.12}

\newcommand{\pEtwoPFSvsE}{<0.001}
\newcommand{\pLLMvsWMEoneOS}{0.0036}
\newcommand{\pLLMvsWMEtwoOS}{0.0017}

\newcommand{\pTXvsWMEtwoOS}{0.39}
\newcommand{\pTXvsWMEtwoPFS}{0.041}
\newcommand{\pcEfourLLM}{0.31}
\newcommand{\pzEfourLLM}{0.49}

\newcommand{\rmapWidthMax}{.025}

\newcommand{\tauEonePFSWM}{0.053}
\newcommand{\tooManyLLM}{77}
\newcommand{\trajGainMax}{18}
\newcommand{\trajGainMin}{15}
\newcommand{\trajValues}{2.5}

\newcommand{\widOSTenErecal}{.912}
\newcommand{\widOSTenKept}{1.01}

\newcommand{\widOSTenLLMrecal}{.901}

\newcommand{\widPFSTenTX}{.670}
\newcommand{\widPFSTenWM}{.662}

\newcommand{\widPFSTwentyKept}{.688}

\newcommand{\zEfourOSE}{.771}
\newcommand{\zEfourOSEonLLM}{.771}
\newcommand{\zEfourOSLLM}{.991}
\newcommand{\zEfourOSWM}{1.05}
\newcommand{\zEfourOSWMonLLM}{.882}
\newcommand{\zEfourPFSB}{1.11}
\newcommand{\zEfourPFSE}{1.16}
\newcommand{\zEfourPFSWM}{1.27}

\newcommand{\OEr}{\mathrm{O/E}}

\title{When Can Patient Models Support Virtual Control Arms?\\A World Model and a Clinical Language Model on 72 Oncology Trials}

\author{
    Yunlong Wang,
    David Ka-Wai Yung,
    Jay Nanavati,
    Xinyan Li,\\
    Raja Shankar,
    Arpit Rajauria,
    Habib Latifizadeh,
    Qiuling Yang
}
\affiliations{
    IQVIA\\
    \{yunlong.wang, ka-wai.yung, jay.nanavati, xinyan.li3, raja.shankar,\\
    arpit.rajauria, habibolla.latifizadeh, qiuling.yang\}@iqvia.com
}

\begin{document}

\maketitle

\begin{abstract}
Early in a trial, few control patients are available, yet the treatment effect still has to be estimated. In this
paper, we study when virtual control patients from a patient model give a reliable treatment effect. We judge them by
the hazard ratio of the trial rather than by patient-level accuracy. We propose a patient world model that simulates
monthly laboratory values, progression and death. We combine it with a hybrid design in which a few real controls
correct the risk level of the model. We test both on public oncology trials from Project Data Sphere. The data cover
72 trials (43{,}793 patients), each hidden from training, and ten randomized trials among them provide the real
hazard ratios. We further perform zero-shot testing on R0, a 4B-parameter clinical language model pretrained on IQVIA patient health records that contain no clinical-trial data. As a fully virtual control, the world model
gives the most accurate hazard ratios for progression-free survival (median bias \errEtwoPFSWM{} against
\errEtwoPFSE{} for gradient boosting). With 10\% of the real controls, its 95\% intervals are \gainWidthPFSTenWM\%
narrower than with these controls alone, the bias is lower, and coverage is \covPFSTenWM\%. Without
fine-tuning, R0 ranks patients by overall survival as well as the models trained on the trials, and its intervals
in the hybrid design are \gainWidthOSTenLLMrecal\% narrower. A patient model can thus sharpen the estimate of a
treatment effect when only a few randomized controls are available.
\end{abstract}

\section{Introduction}

A randomized trial compares a new treatment with a control treatment. In oncology, the control arm is often the
hardest part of the trial to fill. It is expensive and slow to recruit, and many patients are reluctant to enrol
when they may receive the older treatment. Early in development, a sponsor therefore often has to judge a treatment
from a single arm or from a handful of control patients. External controls are accepted in some settings, but they are known to be
biased because patients, hospitals and calendar periods differ from those of the trial
\citep{pocock1976combination,fda2023external}. Model-generated control arms promise more, since a model can adjust for
each patient's baseline. They have rarely been validated against real trials, however \citep{villa2026aiaugmentation},
and a fully virtual control that is wrong by a small factor can reverse a trial's conclusion. We therefore do not
regard virtual patients as evidence for a regulatory submission. The use we have in mind is earlier and internal, when a
sponsor with few real controls wants a sharper estimate of the treatment effect, for example to decide whether a
larger control group is worth recruiting.

We consider two approaches to patient modeling. The first trains a model on past trial or health-record data and
ranges from survival regressions and digital-twin generators \citep{schuler2022increasing,alam2024dtg} to world models
that learn how a patient's state evolves under a treatment \citep{yang2025mewm,xu2025meddreamer}. The second pretrains
a model on large collections of records or text and uses it without task-specific training. Such models forecast
patient timelines zero-shot \citep{waxler2025generative}, and language models turn a patient description into a risk
score \citep{cruz2024risk}. Models of both kinds are usually judged by how well they predict individual patients \citep{qazi2025beyond,bedi2026zeroshot},
but a trial needs something else. A model can rank patients well and still be off by a constant factor in a new trial,
and a constant factor is exactly what changes the estimated hazard ratio.

Our working hypothesis is that patient models learn prognostic information that transfers across trials, while the
absolute level of risk does not. Ranking patients needs only relative risk, whereas a virtual control needs the event rate of
a trial the model has not seen, and this rate shifts from trial to trial for reasons the data may not record. If the
hypothesis holds, training on longitudinal trial data and pretraining should help in different ways, and a few real
controls should be able to supply the missing level.

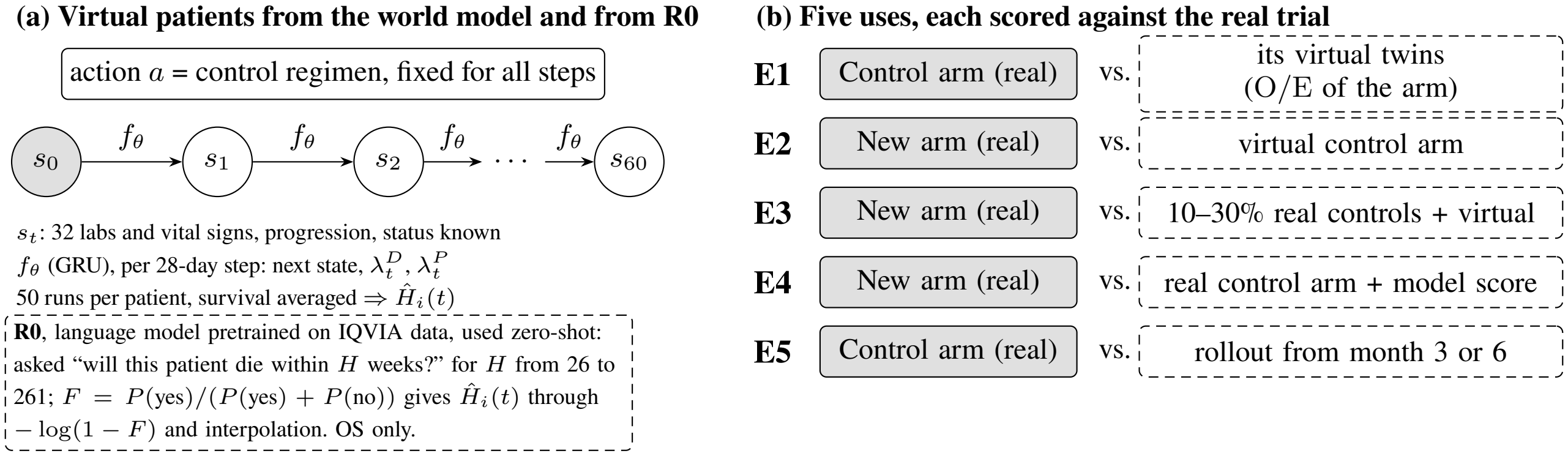
\begin{figure*}[t]
\centering
\begin{tikzpicture}[font=\footnotesize, >={Stealth[length=4pt]},
  st/.style={draw, circle, minimum size=7.5mm, inner sep=0pt},
  box/.style={draw, rounded corners=2pt, inner sep=2.5pt, align=center, minimum height=5.5mm},
  real/.style={box, fill=black!12, text width=26mm},
  virt/.style={box, densely dashed, text width=44mm}]
  \node[anchor=west, font=\small\bfseries] at (-0.45,1.55) {(a) Virtual patients from the world model and from R0};
  \node[st, fill=black!12] (s0) at (0,0) {$s_0$};
  \node[st] (s1) at (1.85,0) {$s_1$};
  \node[st] (s2) at (3.7,0) {$s_2$};
  \node (dd) at (5.05,0) {$\cdots$};
  \node[st] (sK) at (6.3,0) {$s_{60}$};
  \foreach \a/\b in {s0/s1,s1/s2,s2/dd,dd/sK} \draw[->] (\a) -- node[above]{$f_\theta$} (\b);
  \node[box] (act) at (3.1,0.95) {action $a$ = control regimen, fixed for all steps};
  \node[align=left, anchor=north west, font=\scriptsize] at (-0.45,-0.55)
    {$s_t$: 32 labs and vital signs, progression, status known\\
     $f_\theta$ (GRU), per 28-day step: next state, $\lambda^D_t$, $\lambda^P_t$\\
     50 runs per patient, survival averaged $\Rightarrow$ $\hat H_i(t)$};
  \node[box, densely dashed, align=left, anchor=north west, font=\scriptsize, text width=66mm] at (-0.45,-1.65)
    {\textbf{R0}, language model pretrained on IQVIA data, used zero-shot: asked ``will this patient die within
     $H$ weeks?'' for $H$ from 26 to 261; $F=P(\text{yes})/(P(\text{yes})+P(\text{no}))$ gives
     $\hat H_i(t)$ through $-\log(1-F)$ and interpolation. OS only.};
  \node[anchor=west, font=\small\bfseries] at (7.55,1.55) {(b) Five uses, each scored against the real trial};
  \foreach \y/\e/\l/\r in {
      0.95/E1/{Control arm (real)}/{its virtual twins ($\OEr$ of the arm)},
      0.2/E2/{New arm (real)}/{virtual control arm},
      -0.55/E3/{New arm (real)}/{10--30\% real controls + virtual},
      -1.3/E4/{New arm (real)}/{real control arm + model score},
      -2.05/E5/{Control arm (real)}/{rollout from month 3 or 6}} {
    \node[font=\bfseries] at (7.85,\y) {\e};
    \node[real] (L) at (9.75,\y) {\l};
    \node at (11.55,\y) {vs.};
    \node[virt] at (14.1,\y) {\r};
  }
\end{tikzpicture}
\caption{(a) The world model generates a virtual control patient by rolling a learned transition forward from the
patient's real baseline with the action fixed to the control regimen. R0 gives each patient a risk directly.
(b) Five uses of the virtual patients (shaded: real data; dashed: model-based). In E5 the rollout starts from a
patient's observed first months, so it applies to the world model only. Every use is scored against the real
randomized trial, and the trial is hidden from training.}
\label{fig:overview}
\end{figure*}

We test this with three questions. Can patient-level predictions reproduce trial-level treatment effects? What does
each kind of model contribute? And can a few real controls make the models useful? We use public data from
Project Data Sphere \citep{green2015project}, a platform on which trial sponsors share patient-level data with any
registered researcher. It gives 74 harmonized datasets from 72 trials (43{,}793 patients), and we hide each trial
from training. Only 14 trials share both randomized arms, and of these, seven trials with progression-free survival
(PFS) and ten with overall survival (OS) have enough similar control patients in training, so their treatment effects
are the test. For the trained kind, we build a recurrent world
model in the sense of model-based reinforcement learning \citep{ha2018recurrent,hafner2025dreamerv3}. It rolls each
patient forward month by month from the real baseline under the control regimen (Figure~\ref{fig:overview}a). For the
pretrained kind, we use R0, an internal clinical language model built on Qwen3.5 4B \citep{qwen2026qwen35} and trained on IQVIA patient health records. None of the 72 trials is part of its training data, so the public
trials are an external test for it. We ask R0 whether each patient will die within a given number of weeks, so we
test it for OS only. A virtual control is scored by the effect it implies: the bias of
the hazard ratio, the coverage of its interval, false alarms and detected effects (Figure~\ref{fig:overview}b).

We find that patient-level predictions do not yet reproduce trial-level effects on their own, because every method,
both patient models included, shows a systematic trial-level bias that the observed baseline covariates do not
explain. The two models contribute different things. As a fully virtual control, the world model gives PFS hazard ratios about three times
closer to the randomized ones than those of gradient boosting, and ablations trace this gain to the monthly dynamics and
the lab values it is trained on. R0 was trained on a different data source, yet it ranks the patients of the public
trials as well as the world model (OS C-index \cEfourOSLLM{} vs.\ \cEfourOSWMonLLM), although it
predicts too many deaths. With a few real controls, both models give narrower intervals than these controls alone.
The world model gives the narrowest PFS intervals of all methods, although it detects few of the three real PFS
effects. R0's hybrid OS arms become about as accurate as those of the trained methods. Patient models are therefore better used next to a
small randomized control group than in place of it.

We make the following contributions.
\begin{itemize}
\item We build a harmonized corpus of 74 public oncology datasets from Project Data Sphere and a trial-level
  evaluation in which every trial is hidden from training and virtual controls are scored by the treatment effects
  they imply.
\item We show that good patient-level prediction does not give reliable virtual controls, because every method shows
  a trial-level bias that observed covariates do not explain.
\item To our knowledge, we give the first trial-level comparison of a patient world model and a pretrained language
  model. The world model gains PFS accuracy from longitudinal training. The language model, pretrained on IQVIA
  health records that contain no clinical-trial data, ranks the patients of these trials by OS as well as the models
  trained on them, and a few real controls set its level.
\end{itemize}

\section{Related Work}

\paragraph{Medical world models and patient simulators.}
World models learn a transition model and plan or evaluate inside imagined rollouts
\citep{ha2018recurrent,hafner2025dreamerv3}. In medicine, the term now covers simulators of tumor images under
treatment \citep{yang2025mewm} and latent dynamics learned from health records to train treatment policies
\citep{xu2025meddreamer}. Generative models of patient timelines forecast diseases, labs and survival from large record
collections \citep{kraljevic2024foresight,shmatko2025delphi,waxler2025generative,makarov2026twinweaver}. These models
are evaluated at the patient level, and a recent review names interventional validation as the weakest point of the
field \citep{qazi2025beyond}.

\paragraph{Language models as risk predictors.}
Language models can produce risk scores from the probabilities of their answers \citep{cruz2024risk}. Such scores
usually rank individuals well but are miscalibrated. In medicine, probabilities read from answer tokens work better
than probabilities the model writes out \citep{gu2024probabilistic}. Without fine-tuning, language models fall behind
locally trained models \citep{brown2025less} and tend to overestimate mortality \citep{kuo2026ich}, while another
study found reasonable survival times but poor ranking \citep{zambrano2026survprompt}. Calibration checks have been
called for before zero-shot results are trusted \citep{bedi2026zeroshot}. We measure what miscalibration does to a
trial's treatment effect, and how much of it a few real controls can repair.

\paragraph{Synthetic and external control arms.}
External controls built from pooled historical trials can reproduce some randomized results. In metastatic colorectal
cancer, propensity-matched controls from a trial database came close to the hazard ratios of seven trials
\citep{raeisi2026arcad}. Generative models trained within a trial have been used to replace part of its patients, with
mixed results. Conclusions held up to about 40\% replacement in nine cancer trials \citep{elkababji2025augmenting}.
Tabular generators, however, distorted the effect in stroke trials \citep{fernandes2025virtualcontrol}, gave many false
positives across 115 oncology trials \citep{decruyenaere2024inference}, and inflated type I error on Project Data
Sphere trials \citep{chassat2026valid}. Our virtual controls come from other trials or from a model
pretrained on a different data source, and we test them on hidden trials across nine cancer types.

\paragraph{Borrowing and prognostic adjustment.}
When a small randomized control group exists, Bayesian borrowing decides how much to trust external information
\citep{neuenschwander2010summarizing,schmidli2014robust,yang2023sam}, and the bias of external controls can be
estimated on earlier randomized trials \citep{incerti2023metaanalytic}. A model can also enter only as a prognostic
covariate, which keeps randomization intact \citep{schuler2022increasing} and has been qualified by regulators for
continuous outcomes \citep{ema2022procova}. \citet{burman2024digital} compare these two ways of using a learned model
in principle. Our hybrid design applies the same rules to any model, trained or pretrained, with the amount of
borrowing set by its track record on trials that are not evaluated.

\section{Data and Evaluation Protocol}

\subsection{Data}
The Project Data Sphere data are mostly control arms of completed trials. The 26\,GB of raw data come in about ten
sponsor formats. We converted every usable dataset
to one schema with randomization as day 0. The schema holds patients and design (cancer, setting, line, and the
regimen as 32 drugs and 17 drug classes), four biomarkers (RAS, BRAF, HPV, liver metastases), 7.1 million
measurements over time (labs in SI units, tumor size, tumor markers, ECOG, weight, vital signs), and OS and PFS with
event flags. The result covers 74 datasets from 72 trials, with 43{,}793 patients and 17{,}106 deaths in 12 cancer
types, and 14 trials have both randomized arms (Appendix Table~\ref{tab:data}). Of 74 published
median OS and PFS values that we compared, 68 agree with our data within 20\%. Where datasets had censored patients at their last visit, we rebuilt
administrative censoring. Measurements are sparse. A patient has a median of five months with any measurement and 21
months of follow-up.

\subsection{Evaluation Protocol}
\paragraph{Cross-validation by trial.}
We split the trials into five folds. Every trained method is fitted five times and scored only on trials it has not
seen, and two datasets of the same trial share a fold. An arm is \emph{in scope} if the training folds contain at
least 30 control patients with the same cancer, setting and line. All results are on in-scope arms, with identical
flags for every method. These arms come from 51 of the 72 trials and nine of the twelve cancer types. R0 is not trained on any fold and is scored on the same arms.

\paragraph{Observed over expected events.}
Each method gives every patient a cumulative hazard $\hat H_i(t)$ under the control regimen. We summarize an arm by
observed over expected events,
\begin{equation}
\OEr=\frac{\sum_i\delta_i}{\sum_i\hat H_i(T_i)},
\end{equation}
where $T_i$ is the follow-up time and $\delta_i$ the event flag. This ratio handles censoring and estimates the hazard
ratio of the real patients against their virtual twins. Applied to new-treatment patients under the control regimen,
it is the hazard ratio of the new treatment against the virtual control, with naive standard error $1/\sqrt{O}$
on the log scale.

\paragraph{Five experiments.}
\textbf{E1, reproduce a control arm.} For each held-out control arm (\nEonePFS{} PFS and \nEoneOS{} OS arms), we
report the error $|\log\OEr|$. \textbf{E2, replace the control arm.} For each randomized trial and its prespecified
biomarker subgroups, we compare the virtual hazard ratio with the randomized one. There are \nEtwoPFS{} PFS
comparisons from 7 trials, 3 of them with a real effect, and \nEtwoOS{} OS comparisons from 10 trials, 1 with a real
effect. A comparison has a real effect when the 95\% interval of the randomized hazard ratio excludes 1.
\textbf{E3, hybrid control.} We keep a random 10, 20 or 30\% of the real controls (20 draws per trial), combine them
with the virtual control, and compare with the full randomized result. \textbf{E4, prognostic adjustment.} We keep
the full trial and add the model's predicted control risk as a covariate. \textbf{E5, mid-trial update.} At months 3
and 6, we predict the remaining events of patients still at risk from their observed history. In E2 and E3 a virtual
control is scored by the treatment effect it implies. We report the bias of the log hazard ratio against the
randomized one, the coverage of its 95\% interval, false alarms among comparisons without a real effect, and the
share of real effects detected.

\section{Models and Methods}

\subsection{Patient World Model}
\label{sec:wm}
\paragraph{State and transition.}
Every 28 days the state is $s_t=(x_t,p_t,k_t)$. It holds 32 standardized measurements $x_t$ (24 labs, tumor size,
ECOG, weight, three tumor markers, blood pressure and heart rate), the progression flag $p_t$, and a flag $k_t$ that
says whether the progression status is known. A gated recurrent unit \citep{cho2014learning} with hidden state $h_t$
(width 64) reads the state, the time and an embedding $e$ of patient, design and regimen $a$:
\begin{align}
h_{t+1} &= \mathrm{GRU}\big(h_t,[\tilde x_t,p_t,k_t,t/K,e]\big),\\
x_{t+1} &\sim\mathcal N\big(\mu(h_{t+1}),\sigma^2(h_{t+1})\big),\\
p_{t+1} &= \max(p_t,z_{t+1}),\quad z_{t+1}\sim\mathrm{Bern}\big(\lambda^P(h_{t+1})\big),\\
\text{death} &\sim\mathrm{Bern}\big(\lambda^D(h_{t+1})\big),
\end{align}
where $K=60$ is the number of steps and $\tilde x_t$ is the measured value or, where nothing was measured, a draw
from the model's own prediction. We
train on all arms of the training folds with the Gaussian likelihood of measured values plus the discrete-time
survival losses of death and progression \citep{tutz2016modeling}.

\paragraph{Two corrections.}
Two defects that we found on training data changed the model. First, trials without a progression endpoint (all
adjuvant trials) had fed ``not progressed'' at every step, so OS rollouts counted deaths twice. The status-known flag
$k_t$ lets the death head learn deaths with unknown status. Second, hazard heads trained on observed labs see only
self-generated labs in a rollout, and these regress to the mean. Even on training arms, PFS rollouts were too
pessimistic early and too optimistic late. We therefore add the survival losses of a free-running pass, in which only
the baseline is observed and later inputs are the model's own draws. The heads are then trained on the inputs they
get in use.

\paragraph{Virtual control arm.}
From each patient's real baseline we fix $a$ to the control regimen and roll forward 50 times for up to 60 steps.
Deaths are not drawn. Instead, the monthly survival probabilities are multiplied along each run and averaged, which
gives the survival curve $\hat S_i(t)$ and the cumulative hazard $\hat H_i(t)=-\log\hat S_i(t)$. For PFS, progression is held at zero and both hazards end the run. The final model averages ten
training seeds. Single runs differ noticeably, while the bagged version of E shows that averaging alone gives no
advantage (Table~\ref{tab:exp12}).

\paragraph{Transformer variant.}
To test whether the recurrent architecture matters, we replace the GRU cell by a causal Transformer
\citep{vaswani2017attention} of the same width, with everything else unchanged, so that each month attends to the
patient's whole history. We fixed its hyperparameters in advance (details in the appendix).

\subsection{Pretrained Clinical Language Model (R0)}
\label{sec:r0}
R0 is a clinical language model built on Qwen3.5 4B \citep{qwen2026qwen35}. It was pretrained on IQVIA data, several hundred million health records. Details of the training procedure are not disclosed due to proprietary restrictions. Its training data contain no clinical-trial data, so none of the 72 trials is part of them.

We use R0 as it is (zero-shot). For each patient $i$, R0 is prompted with the baseline record along with the question ``will this patient die
within $H$ weeks?'' at five horizons ($H=26$, 52, 104, 156 and 261). We extract the next-token probabilities of the single-token answers
`Yes' and `No' and normalize them to estimate the cumulative risk
of death by horizon $H$:
\[
F_i(H) = \frac{P(\text{Yes})}{P(\text{Yes}) + P(\text{No})}.
\]

Because predictions at individual horizons are made independently, the model may predict a lower cumulative mortality risk at a later horizon than at an earlier one. We therefore enforce monotonicity across horizons using a cumulative maximum:
\[
\widetilde{F}_i(H_j) = \max_{k \leq j} F_i(H_k),
\qquad H_1 < \cdots < H_J.
\]

The cumulative hazard at each horizon is then ${-\log(1-\widetilde{F}_i(H_j))}$, and we interpolate it linearly between the horizons to
obtain $\hat H_i(t)$. R0 then enters every experiment in the same way as the
other methods. We ask it about death only, so we score it for OS, and E5 does not apply to it.
Asking at every fourth week instead gave worse control arms (E1 error 0.644), so we report these five horizons.

\subsection{Standard Methods}
All standard methods are trained on the control patients of the training folds and receive the same baseline inputs
(age, sex, ECOG, weight, ten labs, tumor size, design, drug classes and the four biomarkers).
\textbf{(A) Historical control} is the pooled Kaplan--Meier curve of training control arms with the same cancer,
setting, line and drugs. It requires a pool of 30 patients, which exists for 31 of 43 PFS arms. \textbf{(B)} is a
Weibull regression, and \textbf{(C)} is B fitted on A's pool only. \textbf{(D)} is a discrete-time hazard with a free
monthly baseline and linear effects. \textbf{(E)} is a gradient-boosted discrete-time hazard
\citep{friedman2001greedy,pedregosa2011scikit} with non-linear and time-varying effects, our strongest standard
method. We also average E over ten fits on 80\% subsamples (bagged) to match the world model's seed ensemble. The
\textbf{deep static network} is a multilayer perceptron from baseline to monthly hazards
\citep{gensheimer2019scalable}, that is, the world model without dynamics.

\subsection{Hybrid Control Arms}
\label{sec:hybrid}
Let the kept controls have $O_k$ events and $E_k$ expected events under a method. Their ratio estimates the
trial-level bias of that method, $\ell=\log(O_k/E_k)$, with variance $v=1/O_k$. \emph{Correction} multiplies the
expected events of the virtual control by $e^{\ell}$, with variance $1/O_\mathrm{new}+v$ plus the residual below. \emph{Borrowing} trusts a method in proportion to its track record. It places the prior
$\ell\sim\mathcal N(0,\tau^2_\mathrm{prior})$ on the bias, where $\tau^2_\mathrm{prior}$ is the method's between-trial
spread of $\log\OEr$ on calibration arms that are never evaluated. The bias is then estimated by the posterior mean
$\hat\ell=\ell\,\tau^2_\mathrm{prior}/(\tau^2_\mathrm{prior}+v)$, with variance $(1/v+1/\tau^2_\mathrm{prior})^{-1}$.
The log hazard ratio is $\log(O_\mathrm{new}/E_\mathrm{new})-\hat\ell$. Its variance is $1/O_\mathrm{new}$ plus the
posterior variance plus a small residual $\tau^2_\mathrm{res}$, also estimated on the calibration arms. For the
historical pool (A) this is exactly a MAP prior in normal approximation \citep{neuenschwander2010summarizing}. The
\emph{robust} version uses the prior $0.8\,\mathcal N(0,\tau^2_\mathrm{prior})+0.2\,\mathcal N(0,1)$
\citep{schmidli2014robust}. All methods, R0 included, use the same rules. The reference is the full randomized trial,
which also contains the kept controls and therefore favors the kept controls alone.

\subsection{Prognostic Adjustment and Mid-Trial Update}
For E4 the score is the predicted log cumulative control hazard at 12 months, added to the Cox model of the full
trial. We report the ratio of squared $z$ statistics with and without the score, and the C-index of the score within
each trial. For E5 the world model is teacher-forced on each patient's observed months up to the landmark and then
rolled forward. E is refitted at the landmark with the last observed value of every state variable.

\section{Results}

\begin{table*}[t]
\centering
\small
\begin{tabular}{lcccccc}
\toprule
 & \multicolumn{2}{c}{Exp.~1: control-arm error} & \multicolumn{2}{c}{Exp.~2: bias of HR} & \multicolumn{2}{c}{Exp.~2: false alarms (\%)} \\
\cmidrule(lr){2-3}\cmidrule(lr){4-5}\cmidrule(lr){6-7}
Method & PFS (43) & OS (44) & PFS (15) & OS (20) & PFS & OS \\
\midrule
Historical control (A)$^\dagger$ & .137 & .201 & .110 & .166 & 64 & 71 \\
Weibull regression (B) & .218 & .306 & .165 & \textbf{.150} & 58 & 58 \\
Adjusted historical (C)$^\dagger$ & .245$^{*}$ & .309 & .320$^{*}$ & .198 & 55 & 93 \\
Piecewise hazard (D) & .205 & .352 & .183 & .379$^{*}$ & 67 & 79 \\
Gradient boosting (E) & .173 & \textbf{.197} & .327$^{*}$ & .220 & 67 & 63 \\
Gradient boosting, bagged & .179 & .215 & .340$^{*}$ & .208 & 67 & 63 \\
\midrule
Deep static network & .231 & .239 & .153 & .183 & 67 & 58 \\
World model, Transformer & .173 & .256 & .135$^{*}$ & \textbf{.150} & 50 & 32 \\
World model, GRU (ours) & \textbf{.134} & .223 & \textbf{.098} & .176 & 33 & 32 \\
\midrule
Clinical language model (R0), zero-shot$^\ddagger$ & -- & .503$^{*}$ & -- & .605$^{*}$ & -- & 95 \\
\bottomrule
\end{tabular}

\caption{Fully virtual control arms (E1, E2). Median $|\log\OEr|$ per held-out control arm (E1) and median
$|$bias$|$ of the virtual log hazard ratio (E2); in parentheses, in-scope units. False alarms: share of comparisons
without a real effect in which the naive 95\% interval excludes 1. Bold: best. $^{*}$: world model (GRU)
significantly closer (paired Wilcoxon, $p<0.05$). $^\dagger$A and C need a matching pool and are scored on
\nEonePFSA, \nEoneOSA, \nEtwoPFSA{} and \nEtwoOSA{} units; on these units the world model scores
\errEonePFSWMonA, \errEoneOSWMonA, \errEtwoPFSWMonA{} and \errEtwoOSWMonA. $^\ddagger$Pretrained language model, not
trained on Project Data Sphere, OS only (Section~\ref{sec:r0}).}
\label{tab:exp12}
\end{table*}

\subsection{Fully Virtual Control Arms (E1, E2)}
We start with control arms that contain no real controls (Table~\ref{tab:exp12}). Every method is off by a factor that differs from trial to trial.
On the arms where all three exist, the per-arm $\log\OEr$ of the world model correlates with that of the historical
pool at \corrPFSWMA{} (PFS) and \corrOSWMA{} (OS), and with gradient boosting at \corrPFSWME{} and \corrOSWME.
Methods built in completely different ways thus fail on the same trials in the same direction. The observed baseline
covariates do not explain this bias, which we call the trial offset, and likely sources such as hospitals, supportive
care, scan schedules and calendar period are not in the data.

For reproducing control arms (E1), the world model has the lowest PFS error (\errEonePFSWM{} vs.\ \errEonePFSE{} for
E, $p=\pEonePFSvsE$). It ties with the historical pool on the arms where the pool exists and is not better for OS
($p=\pEoneOSvsE$ against E). Its remaining between-trial variance is still $\hat\tau^2=\tauEonePFSWM$ for PFS, so one
standard deviation corresponds to a trial being off by about 25\%. When the virtual arm replaces the control arm
(E2), every method raises false alarms in about a third or more of the null comparisons, so no fully virtual control
is usable at these rates. Widening the world model's intervals by $\hat\tau^2$ brings its false alarms down to
\faEtwoOSWMcal\% for OS and \faEtwoPFSWMcal\% for PFS, but then none of the real effects is detected.

R0 shows most clearly that ranking patients and reproducing a trial are different tasks. Within the randomized
trials it ranks patients as well as the trained models, with a C-index of \cEfourOSLLM{} against \cEfourOSWMonLLM{}
for the world model and \cEfourOSEonLLM{} for gradient boosting (Table~\ref{tab:exp45}). Its control arms are
nevertheless far off (E1 error \errEoneOSLLM{} vs.\ \errEoneOSWM, $p=\pLLMvsWMEoneOS$). R0 predicts too many deaths in
\tooManyLLM\% of the arms, by a median factor of \factorLLM, and most of all in the first months, before its shortest
horizon. Part of this may come from its training data, which include routine care, where patients are
less selected than trial participants and live shorter \citep{phillips2020gap}. When it replaces the control arm, its bias is \errEtwoOSLLM{} (world model \errEtwoOSWM,
$p=\pLLMvsWMEtwoOS$), and it raises \faEtwoOSLLMcal\% false alarms even with calibrated intervals (world model
\faEtwoOSWMcal\%). Unlike the trained methods, R0 does not fail on the same arms as the world model, since
their per-arm deviations correlate at only \corrOSLLMWM. Most of R0's error is thus its own level rather than the
shared trial offset.

\subsection{Analysis of the World Model and R0}

\begin{table}[t]
\centering
\footnotesize
\setlength{\tabcolsep}{2pt}
\begin{tabular}{lccccc}
\toprule
Version & Seeds & E1 PFS & E1 OS & E2 PFS & E2 OS \\
\midrule
Deep static net (v0) & 3 & .231 & .239 & .153 & .183 \\
GRU v1c, 16 states & 3 & .153 & .272 & .076 & .212 \\
\quad control arms only & 3 & .154 & .247 & .088 & .226 \\
\quad no lab-value loss & 3 & .140 & .238 & .160 & .232 \\
+ status input (v1d) & 10 & .166 & .261 & .082 & .175 \\
+ free-running loss (v1e) & 3 & .174 & .214 & .121 & .184 \\
v1e, 32 states & 3 & .121 & .231 & .093 & .149 \\
v1e, 32 states (final) & 10 & .134 & .223 & .098 & .176 \\
v1e, 32 st., Transformer & 10 & .173 & .256 & .135 & .150 \\
\bottomrule
\end{tabular}

\caption{Development path and ablations of the world model: median error in E1 and median $|$bias$|$ in E2
(in-scope units). Rows with fewer seeds are noisier. Going from three to ten seeds moved the E1 PFS error of the
final model from .121 to .134.}
\label{tab:ablation}
\end{table}

\paragraph{World model.}
As a fully virtual control (E2), the world model gives PFS hazard ratios that are closer to the randomized ones than
those of gradient boosting in \closerEtwoPFSvsE\% of comparisons (median bias \errEtwoPFSWM{} vs.\ \errEtwoPFSE,
$p\pEtwoPFSvsE$). It also raises false alarms in about half as many null comparisons (\faEtwoPFSWM\% vs.\
\faEtwoPFSE\% for PFS, \faEtwoOSWM\% vs.\ \faEtwoOSE\% for OS). The deep static network, given the same inputs, is no
better than the standard methods, so the gain does not come from using a neural network. With the ablations in
Table~\ref{tab:ablation} we locate it in the training signal and the dynamics. Relative to the first recurrent version,
the E2 PFS bias doubles without monthly dynamics (the deep static network) and without the loss on lab values, while
removing the experimental arms of other trials hardly matters. E1 errors change less, as expected if the trial
offset dominates them. The two corrections of Section~\ref{sec:wm} mainly improved OS.

The Transformer variant, trained with the same losses and ten seeds, does not improve on the GRU. Its E1 errors
(\errEonePFSTX{} PFS, \errEoneOSTX{} OS) and its E2 OS bias (\errEtwoOSTX) do not differ significantly from the GRU's
(paired Wilcoxon, $p\ge\pTXvsWMEtwoOS$), and its E2 PFS bias is larger (\errEtwoPFSTX{} vs.\ \errEtwoPFSWM,
$p=\pTXvsWMEtwoPFS$). In hybrid arms its intervals are nearly the same (\widPFSTenTX{} vs.\ \widPFSTenWM{} at 10\%
kept). With more than twice the parameters and four to five times the training time, attention over the whole
history does not help here.

\paragraph{R0.}
R0 was trained on IQVIA data and not on Project Data Sphere. Its score nevertheless orders the patients of a public
trial as well as the scores of models trained on the pooled public trials (Table~\ref{tab:exp45}, $p=\pcEfourLLM$
against the world model). The prognostic signal thus carries over from one data source to ten trials of another. As a covariate in the full randomized trial (E4), it
leaves the OS test statistic nearly unchanged (median $z^2$ ratio \zEfourOSLLM). With the trained scores the statistic falls on
the same comparisons (\zEfourOSWMonLLM{} for the world model and \zEfourOSEonLLM{} for E), although the difference to
the world model is not significant ($p=\pzEfourLLM$). One global factor would not repair R0's level.
After removing the median factor of \factorLLM, its E1 error would still be \errCenteredLLM, above the world model's
\errEoneOSWM, so the level has to be set for each trial.

\subsection{Hybrid Control Arms (E3)}

\begin{table*}[t]
\centering
\small
\setlength{\tabcolsep}{3.5pt}
\begin{tabular}{lcccccccccccc}
\toprule
 & \multicolumn{4}{c}{10\% kept} & \multicolumn{4}{c}{20\% kept} & \multicolumn{4}{c}{30\% kept} \\
\cmidrule(lr){2-5}\cmidrule(lr){6-9}\cmidrule(lr){10-13}
Method & Bias & Width & Cov. & Found & Bias & Width & Cov. & Found & Bias & Width & Cov. & Found \\
\midrule
Kept controls only & .126$^{*}$ & .898$^{*}$ & 98 & 22 & .101$^{*}$ & .688$^{*}$ & 97 & 23 & .089$^{*}$ & .602$^{*}$ & 99 & 38 \\
\midrule
Historical (A) + borrowing & .086 & .755$^{*}$ & 98 & 20 & .088 & .578$^{*}$ & 98 & 47 & .066 & .524 & 99 & 58 \\
Historical (A) + robust MAP & .087 & .775$^{*}$ & 98 & 18 & .088 & .586$^{*}$ & 98 & 47 & .066 & .528 & 99 & 58 \\
\midrule
Boosting (E) + correction & .120$^{*}$ & .808$^{*}$ & 100 & 32 & .104 & .623$^{*}$ & 97 & \textbf{45} & .074$^{*}$ & .595$^{*}$ & 100 & 53 \\
Boosting (E) + borrowing & .112$^{*}$ & .708$^{*}$ & 99 & \textbf{38} & .104$^{*}$ & .581$^{*}$ & 97 & \textbf{45} & .073 & .574$^{*}$ & 100 & 52 \\
Boosting (E) + robust MAP & .109$^{*}$ & .733$^{*}$ & 99 & 37 & .104$^{*}$ & .590$^{*}$ & 97 & \textbf{45} & .073 & .578$^{*}$ & 100 & \textbf{55} \\
\midrule
World model + correction & .107 & .784 & 99 & 7 & .097 & .591 & 98 & 25 & .079 & .553 & 99 & 18 \\
World model + borrowing & \textbf{.081} & \textbf{.662} & 100 & 8 & \textbf{.081} & \textbf{.538} & 99 & 30 & \textbf{.064} & \textbf{.524} & 100 & 20 \\
World model + robust MAP & .083 & .679$^{*}$ & 100 & 8 & .085 & .546$^{*}$ & 99 & 30 & .065 & .528$^{*}$ & 100 & 20 \\
\bottomrule
\end{tabular}

\caption{Hybrid control arms (E3), PFS, 7 trials, 15 comparisons, 20 random draws each. Historical controls (A)
exist for \nTrialsAPFS{} trials and are compared with the world model on those. Bias: median $|$bias$|$ of the log
hazard ratio against the full randomized trial. Width: median width of the 95\% interval (log scale). Cov.: share of
intervals containing the full-trial hazard ratio (\%). Found: share of the 3 real effects detected (\%). Bold: best bias, width and detection rate among the methods scored on all
trials. $^{*}$: world model with borrowing significantly better (trial-bootstrap 95\% interval of the paired
difference of medians excludes 0).}
\label{tab:exp3}
\end{table*}

\begin{table*}[t]
\centering
\small
\setlength{\tabcolsep}{3.5pt}
\begin{tabular}{lcccccccccccc}
\toprule
 & \multicolumn{4}{c}{10\% kept} & \multicolumn{4}{c}{20\% kept} & \multicolumn{4}{c}{30\% kept} \\
\cmidrule(lr){2-5}\cmidrule(lr){6-9}\cmidrule(lr){10-13}
Method & Bias & Width & Cov. & Found & Bias & Width & Cov. & Found & Bias & Width & Cov. & Found \\
\midrule
Kept controls only & .156 & 1.01$^{*}$ & 98 & 5 & .103 & .769$^{*}$ & 99 & 10 & .081 & .673$^{*}$ & 99 & 5 \\
\midrule
Historical (A) + borrowing & .124 & .844$^{*}$ & 99 & -- & .120 & .601 & 97 & -- & .107 & .536 & 95 & -- \\
Historical (A) + robust MAP & .123 & .861$^{*}$ & 99 & -- & .116 & .610 & 98 & -- & .107 & .543 & 95 & -- \\
\midrule
Boosting (E) + correction & .130 & .912$^{*}$ & 97 & 5 & .125 & .691$^{*}$ & 97 & 10 & .101 & .631$^{*}$ & 99 & 5 \\
Boosting (E) + borrowing & .129 & \textbf{.783} & 93 & 0 & .127 & \textbf{.642} & 94 & 0 & .103 & .606$^{*}$ & 98 & 0 \\
Boosting (E) + robust MAP & .123 & .803 & 98 & 0 & .118 & .649$^{*}$ & 97 & 10 & .096 & .610$^{*}$ & 98 & 0 \\
\midrule
World model + correction & .123 & .932 & 98 & 5 & .108 & .687 & 99 & 10 & .086 & .616 & 99 & 5 \\
World model + borrowing & .112 & .816 & 93 & 0 & .108 & .644 & 96 & 0 & .091 & \textbf{.593} & 98 & 0 \\
World model + robust MAP & \textbf{.107} & .837$^{*}$ & 99 & 0 & .099 & .654$^{*}$ & 99 & 10 & .083 & .601$^{*}$ & 100 & 0 \\
\midrule
R0, zero-shot + correction & .140 & .901$^{*}$ & 96 & 10 & \textbf{.098} & .681$^{*}$ & 95 & 10 & \textbf{.080} & .603 & 96 & 5 \\
R0, zero-shot + borrowing & .138 & .847 & 93 & 0 & .102 & .664$^{*}$ & 92 & 10 & .083 & .594 & 94 & 0 \\
\bottomrule
\end{tabular}

\caption{Hybrid control arms (E3), OS, 10 trials, 20 comparisons. Columns and $^{*}$ as in Table~\ref{tab:exp3}.
Bold: best bias and width. R0 uses the same trials, subgroups and draws as the other methods. With a single real OS
effect, the Found column carries little information.}
\label{tab:exp3os}
\end{table*}

\begin{figure}[t]
\centering
\includegraphics[width=\columnwidth]{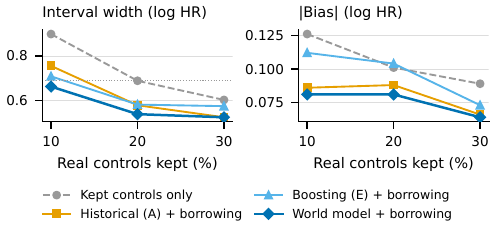}
\caption{Hybrid PFS control arms (E3): interval width and bias against the share of real controls kept. Dotted
line: width of the randomized comparison with 20\% of the controls.}
\label{fig:hybrid}
\end{figure}

A small randomized control group pins down the offset of the trial at hand, and a model fills in the rest.

\paragraph{PFS.}
Table~\ref{tab:exp3} and Figure~\ref{fig:hybrid} show that the world model with borrowing gives the smallest bias at
every share of kept controls and the narrowest intervals, tied only with the historical pool at 30\%, at a coverage
of 99--100\%. At 10\% and 20\%, both differences to gradient boosting with borrowing are significant, and the world
model's interval is narrower in \narrowerPFSvsE\% of the paired units at every share. With 10\% of the real controls,
its intervals (\widPFSTenWM) are narrower than those of the randomized comparison with 20\% (\widPFSTwentyKept), at
smaller bias (\biasPFSTenWM{} vs.\ \biasPFSTwentyKept) and higher coverage. False alarms among clearly null
comparisons (full-trial $p>0.2$) stay at or below \faclearPFSMax\% for all methods in Table~\ref{tab:exp3}. Borrowing is what turns
accuracy without real controls into precision, because with simple correction the world model's bias and width are
close to those of gradient boosting.

We also compare with the standard statistical answer, which is to borrow from a historical pool
\citep{schmidli2014robust}. Such a pool exists
for only \nTrialsAPFS{} of the \nTrialsPFS{} PFS trials and \nTrialsAOS{} of the \nTrialsOS{} OS trials, because the
others have no same-regimen controls in training. On these trials its bias does not differ significantly from the
world model's, and its PFS intervals are wider at 10\% and 20\% kept. It detects more of the real PFS effects
(\foundonAPFSTwentyA\% vs.\ \foundonAPFSTwentyWM\% at 20\% kept) but also raises more false alarms. For OS, these are
\faonAOSTwentyA\% and \faonAOSThirtyA\% of the null comparisons at 20\% and 30\% kept, against \faonAOSTwentyWM\% and
\faonAOSThirtyWM\% for the world model on the same units. A robust MAP prior with a 20\% vague component changes no
conclusion for any method, although it widens the intervals by at most \rmapWidthMax{} and raises the world model's OS
coverage at 10\% kept from \covOSTenWM\% to \covOSTenWMrmap\%.

The detection rate, which rests on three real effects, two of them subgroups of one trial (PRIME), is the weak spot
of the world model. It detects fewer of them than gradient boosting (\foundPFSTwentyWM\% vs.\
\foundPFSTwentyE\% at 20\% kept), and at 10\% and 30\% kept fewer than the kept controls alone. Almost all of the gap
comes from the RAS-mutant subgroup of PRIME, whose real hazard ratio of 1.30 the world model places at 1.17 while
predicting that subgroup's real control arm well ($\OEr=0.96$). With so few effects, we treat bias, width and
coverage as the primary measures, but the narrower intervals have not turned into more detected effects in these
data.

\paragraph{OS.}
For OS we find a smaller hybrid gain for every method (Table~\ref{tab:exp3os}). The world model with borrowing is on par
with gradient boosting, and both give narrower intervals than the kept controls alone. R0 is the method that changes
most, since its fully virtual arms were the worst in Table~\ref{tab:exp12}. With simple correction, its bias is
\biasOSTenLLMrecal{} at 10\% kept and the lowest of all methods at 20\% and 30\% (\biasOSTwentyLLMrecal{} and
\biasOSThirtyLLMrecal). None of the differences to the world model is significant, and at 20\% the bias is
significantly lower than that of the corrected B and E. Its intervals are significantly narrower than those of the
kept controls alone at every share (\widOSTenLLMrecal{} vs.\ \widOSTenKept{} at 10\%).
They are also narrower than those of every other corrected arm in \narrowerLLMrecal\% of the paired units, although
by a small margin (\widOSTenLLMrecal{} vs.\ \widOSTenErecal{} for E at 10\%), at
\covOSTwentyLLMrecal--\covOSTenLLMrecal\% coverage. The kept controls thus supply the level that R0 lacks.

Borrowing suits R0 less well, because it shrinks the estimated bias toward zero while R0's bias is centered well below zero
(median $\log\OEr$ of \medLogOELLM). Its coverage with borrowing is \covOSTwentyLLM--\covOSThirtyLLM\%, below the
nominal 95\%, and its intervals are no narrower than those of the world model with borrowing.
For a model with a level error, correction is the safer rule.

\subsection{Prognostic Adjustment and Mid-Trial Update (E4, E5)}

\begin{table}[t]
\centering
\small
\setlength{\tabcolsep}{4pt}
\begin{tabular}{lccc}
\toprule
\multicolumn{4}{l}{\emph{Exp.~4: prognostic adjustment, median $z^2$ ratio}} \\
Score & PFS & OS & C (PFS) \\
\midrule
Weibull (B) & 1.11$^{*}$ & .901$^{*}$ & \textbf{.591} \\
Boosting (E) & 1.16 & .771 & .574$^{*}$ \\
World model & \textbf{1.27} & \textbf{1.05} & \textbf{.591} \\
\midrule
\multicolumn{4}{l}{\emph{Exp.~4, OS, the 20 in-scope comparisons scored by R0}} \\
Score & C (OS) & $z^2$ ratio & \\
\midrule
Weibull (B) & .634 & .853 &  \\
Boosting (E) & \textbf{.643} & .771 &  \\
World model & .641 & .882 &  \\
R0, zero-shot & .640 & \textbf{.991} &  \\
\midrule
\multicolumn{4}{l}{\emph{Exp.~5: mid-trial update, error after month 3 / 6}} \\
Method & PFS & OS & \\
\midrule
World model, updated & \textbf{.148} / \textbf{.207} & .255 / .267 &  \\
World model, baseline only & .150 / .213 & \textbf{.200} / \textbf{.213} &  \\
Boosting (E), refitted & .195 / .248 & .307 / .302 &  \\
Boosting (E), baseline only & .238 / .280 & .232 / .251 &  \\
\bottomrule
\end{tabular}

\caption{Top (E4): median ratio of squared $z$ statistics with and without the score as a covariate
(\nEfourPFS{} PFS and \nEfourOS{} OS comparisons; $>1$: the statistic is larger with the score), and median within-trial C-index for PFS.
$^{*}$: world model significantly higher (paired Wilcoxon). Middle (E4): the \ncEfourOSLLM{} in-scope OS comparisons
on which R0 was run (\nzEfourOSLLM{} for the $z^2$ ratio). Bottom (E5): median $|\log\OEr|$ of the events after month
3 / 6 among patients still at risk (43 PFS arms at month 3 and 41 at month 6, 44 OS arms). Bold: best in each column.}
\label{tab:exp45}
\end{table}

Keeping the full randomized trial and using the model only as a covariate is the most conservative use
(Table~\ref{tab:exp45}). The world model's score raises the PFS test statistic by a median factor of \zEfourPFSWM,
against \zEfourPFSB{} for the Weibull score ($p=\pEfourPFSvsB$) and \zEfourPFSE{} for gradient boosting
($p=\pEfourPFSvsE$). For OS, over all \nEfourOS{} comparisons, it is the only trained score whose median
ratio is not below 1 (\zEfourOSWM{} vs.\ \zEfourOSE{} for E, $p=\pEfourOSvsE$).

Unlike a one-step predictor, a world model can continue a simulation from a patient's observed history, but in E5 we
found no benefit from this. After months 3 and 6 the world model is the most accurate method for PFS, but its
updated predictions are no better than its baseline-only predictions, and for OS updating makes them worse.
Refitting E at the landmark is less accurate than the world model, though not significantly (PFS:
$p=\pEfivePFSThree$ and $p=\pEfivePFSSix$). The likely reason is again the trial offset, since a patient's own early
data do not reveal how the trial as a whole will deviate.

\section{Discussion}

\paragraph{Relative risk transfers, the level does not.}
The results support the working hypothesis. Scores from very different models, including one that was trained on a
different data source, rank the patients of a trial about equally well (OS C-index \cEfourOSBonLLM--\cEfourOSEonLLM),
yet none of them predicts the event rate of a new trial reliably. For the trained methods the miss is a shared trial offset, and
for R0 it is mainly its own level. This is the long-standing view of the historical-control literature
\citep{pocock1976combination,neuenschwander2010summarizing}, now measured for learned and pretrained models. Better
patient models reduce the error, but they cannot remove what is not in the data.

\paragraph{Hybrid designs are the realistic use.}
A small randomized control group estimates the level, and the model supplies the rest, but how the two are combined
should depend on the model. A model whose errors scatter around zero can be trusted in proportion to its track
record, which is where the world model is most useful. With 10\% of the real controls it gives PFS intervals
narrower than a randomized control group of 20\%. A model with a level error, such as R0, should simply be corrected.
Both rules can be fixed before a trial starts, because each method's reliability is estimated on trials that are not
evaluated. However, the world model's narrower intervals did not lead to more detected effects, and with only three real PFS
effects we cannot say whether
a hybrid arm finds more effects than a larger control group would. We also did not test a sequential rule that
decides from the hybrid estimate whether to recruit more controls.

\paragraph{Pretrained risk ranking transfers to another data source.}
The two kinds of model need different resources. The world model needs pooled patient-level trial data with monthly
measurements, which are scarce and costly to harmonize, and its gain is tied to them. R0 was trained once on IQVIA
patient health records and was applied to the public trials as it is, so the transfer came
at no additional training cost. We did not compare R0 with its untuned backbone, so we cannot separate the contribution of the IQVIA data from
that of the language model itself. Fine-tuning R0 on the public trials, extending it to progression, or giving its risk score to the world model as an input are natural next steps.

\paragraph{What is world-model specific.}
For survival under a fixed regimen, the task is a prediction problem, and a world model is a predictor with a richer
training signal. Our model has a state equation and generates virtual controls by imagination rollouts, as
reinforcement-learning world models do \citep{hafner2025dreamerv3}, but it has no reward, policy or planning. A
virtual control evaluates one fixed regimen, which is policy evaluation of a constant policy. The data could not
support more, because only 7\% of patients have a treatment end date and treatment after progression is rarely
recorded.
This is also the most likely reason why OS, which depends on later treatment, shows no advantage. Recorded
time-varying actions and a stochastic latent state that takes up the trial offset are the natural extensions.

\paragraph{Limitations.}
There is no untouched test set, because model versions and the borrowing rule were chosen while looking at the same
cross-validated results. Borrowing was introduced after simple correction did not beat gradient boosting, so the
numbers are somewhat optimistic. The randomized trials are few (7 for PFS, 10 for OS) and have four real effects in
total, so detection rates are coarse. R0 is a single pretrained model, tested for OS only and without fine-tuning.
Its training data contain no clinical-trial data, but we have not examined
whether its backbone saw published reports of these trials. PFS
definitions differ across trials, and measurements usually stop at progression, which makes missingness informative.
All data come from one platform of mostly older trials.

\section{Conclusion}
We asked when patient models can support virtual control arms, and tested a trained world model and a pretrained
language model on public oncology trials. Neither can yet replace a randomized control group, because good
patient-level prediction does not fix the event rate of a new trial, but with a small real control group both give
narrower intervals than that group alone. The world model, allowed to borrow in proportion to its reliability, gives the most precise PFS comparisons
of all methods we tested, although it detects few of the real effects. R0, pretrained on a different data source and corrected by the kept controls, gives OS arms about as accurate as those of the
trained methods. For OS the gains of both models
remain small. Trials with full treatment histories would allow testing what only a world model can do, which is to
simulate treatments that change over time.

\section*{Acknowledgments}
This publication is based on research using information obtained from data.projectdatasphere.org which is
maintained by Project Data Sphere. Neither Project Data Sphere nor the owner(s) of any information from the web
site have contributed to, approved or are in any way responsible for the contents of this publication.

\bibliography{refs}

@article{pocock1976combination,
  author  = {Pocock, Stuart J.},
  title   = {The combination of randomized and historical controls in clinical trials},
  journal = {Journal of Chronic Diseases},
  volume  = {29},
  number  = {3},
  pages   = {175--188},
  year    = {1976}
}

@article{schuler2022increasing,
  author  = {Schuler, Alejandro and Walsh, David and Hall, Diana and Walsh, Jon and Fisher, Charles},
  title   = {Increasing the efficiency of randomized trial estimates via linear adjustment for a prognostic score},
  journal = {The International Journal of Biostatistics},
  volume  = {18},
  number  = {2},
  pages   = {329--356},
  year    = {2022},
  doi     = {10.1515/ijb-2021-0072}
}

@article{green2015project,
  author  = {Green, Angela K. and Reeder-Hayes, Katherine E. and Corty, Robert W. and Basch, Ethan and Milowsky, Mathew I. and Dusetzina, Stacie B. and Bennett, Antonia V. and Wood, William A.},
  title   = {The {P}roject {D}ata {S}phere initiative: accelerating cancer research by sharing data},
  journal = {The Oncologist},
  volume  = {20},
  number  = {5},
  pages   = {464--e20},
  year    = {2015},
  doi     = {10.1634/theoncologist.2014-0431}
}

@book{tutz2016modeling,
  author    = {Tutz, Gerhard and Schmid, Matthias},
  title     = {Modeling Discrete Time-to-Event Data},
  publisher = {Springer},
  year      = {2016}
}

@inproceedings{cho2014learning,
  author    = {Cho, Kyunghyun and van Merri{\"e}nboer, Bart and Gulcehre, Caglar and Bahdanau, Dzmitry and
               Bougares, Fethi and Schwenk, Holger and Bengio, Yoshua},
  title     = {Learning Phrase Representations using {RNN} Encoder--Decoder for Statistical Machine Translation},
  booktitle = {Proceedings of EMNLP},
  pages     = {1724--1734},
  year      = {2014}
}

@inproceedings{kingma2015adam,
  author    = {Kingma, Diederik P. and Ba, Jimmy},
  title     = {Adam: A Method for Stochastic Optimization},
  booktitle = {International Conference on Learning Representations},
  year      = {2015}
}

@inproceedings{paszke2019pytorch,
  author    = {Paszke, Adam and Gross, Sam and Massa, Francisco and others},
  title     = {{PyTorch}: An Imperative Style, High-Performance Deep Learning Library},
  booktitle = {Advances in Neural Information Processing Systems},
  volume    = {32},
  year      = {2019}
}

@article{davidson2019lifelines,
  author  = {Davidson-Pilon, Cameron},
  title   = {lifelines: survival analysis in {P}ython},
  journal = {Journal of Open Source Software},
  volume  = {4},
  number  = {40},
  pages   = {1317},
  year    = {2019}
}

@article{neuenschwander2010summarizing,
  author  = {Neuenschwander, Beat and Capkun-Niggli, Gorana and Branson, Michael and Spiegelhalter, David J.},
  title   = {Summarizing historical information on controls in clinical trials},
  journal = {Clinical Trials},
  volume  = {7},
  number  = {1},
  pages   = {5--18},
  year    = {2010},
  doi     = {10.1177/1740774509356002}
}

@article{friedman2001greedy,
  author  = {Friedman, Jerome H.},
  title   = {Greedy function approximation: a gradient boosting machine},
  journal = {The Annals of Statistics},
  volume  = {29},
  number  = {5},
  pages   = {1189--1232},
  year    = {2001}
}

@article{pedregosa2011scikit,
  author  = {Pedregosa, Fabian and Varoquaux, Ga{\"e}l and Gramfort, Alexandre and others},
  title   = {Scikit-learn: Machine Learning in {P}ython},
  journal = {Journal of Machine Learning Research},
  volume  = {12},
  pages   = {2825--2830},
  year    = {2011}
}

@article{schmidli2014robust,
  author  = {Schmidli, Heinz and Gsteiger, Sandro and Roychoudhury, Satrajit and O'Hagan, Anthony and Spiegelhalter, David and Neuenschwander, Beat},
  title   = {Robust meta-analytic-predictive priors in clinical trials with historical control information},
  journal = {Biometrics},
  volume  = {70},
  number  = {4},
  pages   = {1023--1032},
  year    = {2014},
  doi     = {10.1111/biom.12242}
}

@inproceedings{vaswani2017attention,
  author    = {Vaswani, Ashish and Shazeer, Noam and Parmar, Niki and Uszkoreit, Jakob and Jones, Llion and Gomez, Aidan N. and Kaiser, {\L}ukasz and Polosukhin, Illia},
  title     = {Attention Is All You Need},
  booktitle = {Advances in Neural Information Processing Systems},
  volume    = {30},
  year      = {2017}
}

@article{gensheimer2019scalable,
  author  = {Gensheimer, Michael F. and Narasimhan, Balasubramanian},
  title   = {A scalable discrete-time survival model for neural networks},
  journal = {PeerJ},
  volume  = {7},
  pages   = {e6257},
  year    = {2019}
}

@misc{fda2023external,
  author       = {{U.S. Food and Drug Administration}},
  title        = {Considerations for the Design and Conduct of Externally Controlled Trials for Drug and Biological Products: Draft Guidance for Industry},
  year         = {2023}
}

@article{villa2026aiaugmentation,
  title   = {{AI}-based augmentation of oncology clinical trials},
  author  = {Villa, A. and Eadie, A. L. and Synnott, D. and Roman{\`o}, R. and Piffoux, M. and Wong, E. Y. T. and others},
  journal = {Nature Reviews Clinical Oncology},
  volume  = {23},
  number  = {11},
  pages   = {831--848},
  year    = {2026},
  doi     = {10.1038/s41571-026-01189-0}
}

@article{raeisi2026arcad,
  title   = {Reproducibility of overall survival in metastatic colorectal cancer randomized trials using {ARCAD}-derived external control arms},
  author  = {Raeisi, Morteza and Andr{\'e}, Thierry and Shi, Qian and Yoshino, Takayuki and Adams, Richard and Cremolini, Chiara and others},
  journal = {Journal of the National Cancer Institute},
  year    = {2026},
  pages   = {djag291},
  doi     = {10.1093/jnci/djag291},
  note    = {Advance article, published online 22 August 2026}
}

@misc{alam2024dtg,
  title     = {Digital Twin Generators for Disease Modeling},
  author    = {Alam, Nameyeh and Basilico, Jake and Bertolini, Daniele and Casie Chetty, Satish and D'Angelo, Heather and Douglas, Ryan and others},
  year      = {2024},
  howpublished = {arXiv:2405.01488}
}

@inproceedings{makarov2026twinweaver,
  title     = {{TwinWeaver}: An {LLM}-Based Foundation Model Framework for Pan-Cancer Digital Twins},
  author    = {Makarov, Nikita and Bordukova, Maria and Voith von Voithenberg, Lena and Pivel-Villanueva, Estrella and Mielke, Sabrina and Wickes, Jonathan and Wang, Hanchen and Ma, Mingyu Derek and Choi, Keunwoo and Cho, Kyunghyun and Ra, Stephen and Rodriguez-Esteban, Raul and Schmich, Fabian and Menden, Michael},
  booktitle = {Proceedings of the 43rd International Conference on Machine Learning},
  series    = {PMLR},
  volume    = {306},
  pages     = {85853--85893},
  year      = {2026}
}

@inproceedings{qazi2025beyond,
  title     = {Beyond Generative AI: World Models for Clinical Prediction, Counterfactuals, and Planning},
  author    = {Qazi, Mohammad Areeb and Nadeem, Maryam and Yaqub, Mohammad},
  booktitle = {NeurIPS 2025 Workshop on Bridging Language, Agent, and World Models for Reasoning and Planning (LAW)},
  year      = {2025},
  note      = {arXiv:2511.16333}
}

@inproceedings{ha2018recurrent,
  title     = {Recurrent World Models Facilitate Policy Evolution},
  author    = {Ha, David and Schmidhuber, J{\"u}rgen},
  booktitle = {Advances in Neural Information Processing Systems},
  volume    = {31},
  year      = {2018}
}

@article{hafner2025dreamerv3,
  title     = {Mastering diverse control tasks through world models},
  author    = {Hafner, Danijar and Pasukonis, Jurgis and Ba, Jimmy and Lillicrap, Timothy},
  journal   = {Nature},
  volume    = {640},
  number    = {8059},
  pages     = {647--653},
  year      = {2025},
  doi       = {10.1038/s41586-025-08744-2}
}

@inproceedings{yang2025mewm,
  title     = {Medical World Model},
  author    = {Yang, Yijun and Wang, Zhao-Yang and Liu, Qiuping and Sun, Shuwen and Wang, Kang and Chellappa, Rama and Zhou, Zongwei and Yuille, Alan and Zhu, Lei and Zhang, Yu-Dong and Chen, Jieneng},
  booktitle = {Proceedings of the IEEE/CVF International Conference on Computer Vision (ICCV)},
  pages     = {8319--8329},
  year      = {2025},
  doi       = {10.1109/ICCV51701.2025.00779}
}

@misc{xu2025meddreamer,
  title     = {{medDreamer}: Model-Based Reinforcement Learning with Latent Imagination on Complex {EHRs} for Clinical Decision Support},
  author    = {Xu, Qianyi and Habib, Gousia and Wu, Feng and Perera, Dilruk and Feng, Mengling},
  year      = {2025},
  howpublished = {arXiv:2505.19785}
}

@article{kraljevic2024foresight,
  title     = {Foresight---a generative pretrained transformer for modelling of patient timelines using electronic health records: a retrospective modelling study},
  author    = {Kraljevic, Zeljko and Bean, Dan and Shek, Anthony and Bendayan, Rebecca and Hemingway, Harry and Au Yeung, Joshua and others},
  journal   = {The Lancet Digital Health},
  volume    = {6},
  number    = {4},
  pages     = {e281--e290},
  year      = {2024},
  doi       = {10.1016/S2589-7500(24)00025-6}
}

@article{shmatko2025delphi,
  title     = {Learning the natural history of human disease with generative transformers},
  author    = {Shmatko, Artem and Jung, A. W. and Gaurav, K. and Brunak, S. and Mortensen, L. H. and Birney, E. and Fitzgerald, T. and Gerstung, M.},
  journal   = {Nature},
  volume    = {647},
  number    = {8088},
  pages     = {248--256},
  year      = {2025},
  doi       = {10.1038/s41586-025-09529-3}
}

@article{elkababji2025augmenting,
  title   = {Augmenting Insufficiently Accruing Oncology Clinical Trials Using Generative Models: Validation Study},
  author  = {El Kababji, Samer and Mitsakakis, Nicholas and Jonker, Elizabeth and Beltran-Bless, Ana-Alicia and Pond, Gregory and Vandermeer, Lisa and others},
  journal = {Journal of Medical Internet Research},
  volume  = {27},
  pages   = {e66821},
  year    = {2025},
  doi     = {10.2196/66821}
}

@misc{fernandes2025virtualcontrol,
  title     = {Evaluating virtual-control-augmented trials for reproducing treatment effect from original {RCTs}},
  author    = {Fernandes, Alex and Porcher, Rapha{\"e}l and Tran, Viet-Thi and Petit, Fran{\c{c}}ois},
  year      = {2025},
  howpublished = {arXiv:2507.16048}
}

@article{decruyenaere2024inference,
  title   = {Inference failure with synthetic arms: Empirical application to phase {III} oncology trials},
  author  = {Decruyenaere, A. and Dehaene, H. and Rabaey, P. and Polet, C. and Decruyenaere, J. and Demeester, T. and Vansteelandt, S. and Rottey, S.},
  journal = {Annals of Oncology},
  volume  = {35},
  number  = {Suppl 2},
  pages   = {S526--S527},
  year    = {2024},
  doi     = {10.1016/j.annonc.2024.08.738},
  note    = {ESMO Congress 2024, Abstract 672P}
}

@inproceedings{chassat2026valid,
  title     = {Toward Valid Generative Clinical Trial Data with Survival Endpoints},
  author    = {Chassat, Perrine and Nguyen, Van Tuan and Ducrot, Lucas and Lanoy, Emilie and Guilloux, Agathe},
  booktitle = {Proceedings of the Fifth Machine Learning for Health Symposium},
  series    = {PMLR},
  volume    = {297},
  pages     = {759--791},
  year      = {2026}
}

@article{yang2023sam,
  title={{SAM}: Self-adapting mixture prior to dynamically borrow information from historical data in clinical trials},
  author={Yang, Peng and Zhao, Yuansong and Nie, Lei and Vallejo, Jonathon and Yuan, Ying},
  journal={Biometrics}, volume={79}, number={4}, pages={2857--2868}, year={2023}, doi={10.1111/biom.13927}}

@article{incerti2023metaanalytic,
  title={A meta-analytic framework to adjust for bias in external control studies},
  author={Incerti, Devin and Bretscher, Michael T. and Lin, Ray and Harbron, Chris},
  journal={Pharmaceutical Statistics}, volume={22}, number={1}, pages={162--180}, year={2023}, doi={10.1002/pst.2266}}

@misc{ema2022procova,
  author       = {{European Medicines Agency}},
  title        = {Qualification opinion for Prognostic Covariate Adjustment ({PROCOVA})},
  year         = {2022},
  howpublished = {EMADOC-1700519818-907465. Adopted by CHMP 15 September 2022}
}

@article{burman2024digital,
  title={Digital twins and {B}ayesian dynamic borrowing: Two recent approaches for incorporating historical control data},
  author={Burman, Carl-Fredrik and Hermansson, Erik and Bock, David and Franz{\'e}n, Stefan and Svensson, David},
  journal={Pharmaceutical Statistics}, volume={23}, number={5}, pages={611--629}, year={2024}, doi={10.1002/pst.2376}}

@misc{waxler2025generative,
  title     = {Generative Medical Event Models Improve with Scale},
  author    = {Waxler, Shane and Blazek, Paul and White, Davis and Sneider, Daniel and Chung, Kevin and Nagarathnam, Mani and others},
  year      = {2025},
  howpublished = {arXiv:2508.12104}
}

@inproceedings{cruz2024risk,
  title     = {Evaluating language models as risk scores},
  author    = {Cruz, Andr{\'e} F. and Hardt, Moritz and Mendler-D{\"u}nner, Celestine},
  booktitle = {Advances in Neural Information Processing Systems},
  volume    = {37},
  year      = {2024},
  note      = {arXiv:2407.14614}
}

@article{gu2024probabilistic,
  title   = {Probabilistic medical predictions of large language models},
  author  = {Gu, Bowen and Desai, Rishi J. and Lin, Kueiyu Joshua and Yang, Jie},
  journal = {npj Digital Medicine},
  volume  = {7},
  pages   = {367},
  year    = {2024},
  doi     = {10.1038/s41746-024-01366-4}
}

@article{brown2025less,
  title   = {Large language models are less effective at clinical prediction tasks than locally trained machine learning models},
  author  = {Brown, Katherine E. and Yan, Chao and Li, Zhuohang and Zhang, Xinmeng and Collins, Benjamin X. and Chen, You and Clayton, Ellen Wright and Kantarcioglu, Murat and Vorobeychik, Yevgeniy and Malin, Bradley A.},
  journal = {Journal of the American Medical Informatics Association},
  volume  = {32},
  number  = {5},
  pages   = {811--822},
  year    = {2025},
  doi     = {10.1093/jamia/ocaf038}
}

@article{bedi2026zeroshot,
  title   = {How to interpret `zero-shot' results from generative {EHR} models},
  author  = {Bedi, Suhana and Fries, Jason Alan and Shah, Nigam H.},
  journal = {Nature Medicine},
  volume  = {32},
  number  = {2},
  pages   = {404--406},
  year    = {2026},
  doi     = {10.1038/s41591-025-04094-8}
}

@misc{zambrano2026survprompt,
  title        = {Large Language Models are Approximate Survival Estimators},
  author       = {Zambrano Chaves, Juan M. and Argaw, Peniel and Ueno, Risa and Bifulco, Carlo and Young, Kristina and Leidner, Rom and Naumann, Tristan and Poon, Hoifung},
  year         = {2026},
  howpublished = {arXiv:2609.38181}
}

@article{kuo2026ich,
  title   = {Prompt-Sensitive Decision Behavior of Large Language Models in Intensive Care Unit Mortality Prediction for Spontaneous Intracerebral Hemorrhage: Comparative Benchmarking Study},
  author  = {Kuo, J. R. and Chen, G. Y. and Yap, X. V. and Li, C. C. and Kuo, Y. D. and Liu, C. F.},
  journal = {Journal of Medical Internet Research},
  volume  = {28},
  pages   = {e29701},
  year    = {2026},
  doi     = {10.2196/29701}
}

@misc{qwen2026qwen35,
  title        = {{Qwen3.5}: Towards Native Multimodal Agents},
  author       = {{Qwen Team}},
  year         = {2026},
  month        = feb,
  howpublished = {\url{https://qwen.ai/blog?id=qwen3.5}}
}

@article{phillips2020gap,
  title   = {Assessing the efficacy-effectiveness gap for cancer therapies: A comparison of overall survival and toxicity between clinical trial and population-based, real-world data for contemporary parenteral cancer therapeutics},
  author  = {Phillips, Cameron M. and Parmar, Ambica and Guo, Helen and Schwartz, Deborah and Isaranuwatchai, Wanrudee and Beca, Jaclyn and Dai, Wei and Arias, Jessica and Gavura, Scott and Chan, Kelvin K. W.},
  journal = {Cancer},
  volume  = {126},
  number  = {8},
  pages   = {1717--1726},
  year    = {2020}
}

\appendix

\section{Data and Implementation Details}
\begin{table}[h]
\centering
\footnotesize
\setlength{\tabcolsep}{2.5pt}
\begin{tabular}{lrrrrrr}
\toprule
Cancer & Sets & Trials & RCTs & Patients & Control & Deaths \\
\midrule
Colorectal & 14 & 12 & 6 & 11,537 & 7,407 & 4,550 \\
Breast & 11 & 11 & 1 & 9,574 & 7,634 & 1,701 \\
Prostate & 14 & 14 & 0 & 9,407 & 9,407 & 2,347 \\
NSCLC & 8 & 8 & 0 & 3,462 & 3,462 & 2,207 \\
Mixed solid & 2 & 2 & 0 & 2,306 & 2,306 & 1,121 \\
SCLC & 9 & 9 & 4 & 2,071 & 1,442 & 1,553 \\
Head \& neck & 4 & 4 & 1 & 1,630 & 1,370 & 1,143 \\
Pancreatic & 5 & 5 & 1 & 1,317 & 1,135 & 1,058 \\
Gastric & 3 & 3 & 1 & 1,200 & 934 & 796 \\
HCC & 1 & 1 & 0 & 542 & 542 & 386 \\
RCC & 1 & 1 & 0 & 385 & 385 & 37 \\
Glioblastoma & 2 & 2 & 0 & 362 & 362 & 207 \\
\midrule
Total & 74 & 72 & 14 & 43,793 & 36,386 & 17,106 \\
\bottomrule
\end{tabular}

\caption{Harmonized data by cancer type. Control pts: patients on a control regimen. RCTs: trials with both arms.}
\label{tab:data}
\end{table}

\paragraph{Grid and inputs.}
Step 0 is the baseline (days $-42$ to 1; value closest to day 0); step $k\ge1$ covers days $(28(k-1),28k]$, up to 60
steps (4.6 years). The 32 state variables are hemoglobin, albumin, LDH, alkaline phosphatase, neutrophils,
platelets, white cells, creatinine, AST, bilirubin, sum of target-lesion diameters, ECOG, weight, PSA, CEA, CA19-9,
ALT, potassium, sodium, total protein, calcium, magnesium, phosphate, chloride, glucose, lymphocytes, monocytes,
eosinophils, urate, bicarbonate, systolic blood pressure and heart rate; skewed ones are log-transformed, all are
standardized and clipped at $\pm6$. Variables whose units could not be harmonized across trials were left out.
Static inputs: age, sex, cancer, setting, line, and RAS, BRAF, HPV and liver metastases coded $+1/-1/0$ (unknown).
Regimen: 32 drugs, 17 drug classes and a placebo flag.

\paragraph{Training.}
Context embedding width 32, GRU width 64, heads for mean and log-variance of every state variable and for the death
and progression probabilities. Adam \citep{kingma2015adam}, learning rate $2\cdot10^{-3}$, weight decay $10^{-5}$,
gradient clipping at 5, early stopping on 10\% of the training patients (patience 5). One fold trains in 10--25
minutes on CPU \citep{paszke2019pytorch}. The Transformer variant has two pre-norm layers, four heads, feed-forward
width 128 and a learned embedding per step. Because its input at step $t$ depends on the draw at step $t-1$, it runs
step by step with a key--value cache. Baselines use lifelines \citep{davidson2019lifelines} and scikit-learn
\citep{pedregosa2011scikit}; covariates missing in more than half of the training rows are dropped, the rest
median-imputed with missing indicators. Giving the baselines the 16 additional state variables made them worse
(missingness patterns identify trials), so we report each baseline in its better version.

\paragraph{Statistics.}
The trial offset over in-scope arms is
\[
\hat\tau^2=\max\big\{0,\,\hat s^2-\mathrm{median}(1/O)\big\},
\]
with the robust spread $\hat s=1.4826\,\mathrm{MAD}(\log\OEr)$. Paired comparisons in E1, E2 and E4 use the Wilcoxon
signed-rank test on paired absolute errors (or $z^2$ ratios); E3 uses 95\% bootstrap intervals for the difference of
medians that resample whole trials (4{,}000 draws), because draws and subgroups of one trial are not independent.

\section{Trajectory Accuracy}
On \trajValues{} million held-out first-year lab values, the world model's predicted state has a
\trajGainMin--\trajGainMax\% lower root mean squared error than the carried-forward baseline at every horizon.
Standard survival methods do not generate trajectories.

\end{document}